%% file: arXiv.tex
\documentclass[10pt,twocolumn,letterpaper]{article}

\usepackage[pagenumbers]{cvpr}

\input{preamble}

\definecolor{cvprblue}{rgb}{0.21,0.49,0.74}
\usepackage[breaklinks,colorlinks,allcolors=cvprblue]{hyperref}

\title{Prototype-Grounded World Model for Tooth Alignment
with Joint-Embedding Predictive Architecture}

\author{
Yeying Fan$^{1}$ \quad
Tianle Dai$^{1}$ \quad
Yukun Wang$^{1}$ \quad
Changsong Lei$^{1}$ \\
Shaofeng Wang$^{2}$ \quad
Huankun Sheng$^{1}$ \quad
Ming Li$^{1}$ \quad
Yong-Jin Liu$^{1}$\thanks{Corresponding author:
liuyongjin@tsinghua.edu.cn}\\[5pt]
$^{1}$Department of Computer Science and Technology,
Tsinghua University, Beijing 100084, China\\
$^{2}$Beijing Stomatological Hospital,
Capital Medical University, Beijing 100069, China
}

\begin{document}
\maketitle

\input{sec/0_abstract}
\input{sec/1_intro}
\input{sec/2_relatedworks}
\input{sec/3_method}

\input{sec/4_exper}

\input{sec/5_conclusion}


\section*{LLM Usage Statement}
We used ChatGPT (OpenAI) to assist with language polishing,
LaTeX formatting, and code debugging. All research design,
dataset construction, experimental evaluation, and scientific
conclusions were independently conducted and verified by
the authors.

{
    \small
    \bibliographystyle{ieeenat_fullname}
    \bibliography{main}
}

\clearpage
\input{sec/X_suppl}

\end{document}

%% file: preamble.tex
\usepackage{afterpage}
\usepackage{pifont}
\newcommand{\cmark}{\ding{51}}
\newcommand{\xmark}{\ding{55}}



%% file: sec/0_abstract.tex
\begin{abstract}
3D tooth alignment is a critical task in digital orthodontics, as it has important implications for oral health and quality of life. Existing methods primarily predict a single post-treatment tooth arrangement from initial geometry, overlooking the effects of different treatment intentions on treatment processes and outcomes. In clinical practice, orthodontists draw on previous cases to inform clinical judgments and formulate treatment intentions. 
Inspired by this practice, we propose a prototype-grounded world model for tooth alignment that rolls out post-treatment tooth arrangements under different treatment intentions, while supporting clinician-in-the-loop interaction during the rollout.
Specifically, an LLM-based policy agent proposes candidate treatment intentions. Prototype-grounded dynamics integrates target-state prediction based on the joint-embedding predictive architecture (JEPA) with hierarchical retrieval from a tooth-action prototype bank, leveraging historical action patterns to bridge abstract treatment intentions and concrete tooth actions. Finally, inference independently rolls out post-treatment arrangements under alternative treatment intentions. Extensive ablation and comparative experiments demonstrate the effectiveness and superiority of our method, highlighting its potential in orthodontic treatment.
\end{abstract}

%% file: sec/1_intro.tex

\section{Introduction}
\label{sec:intro}

Automatic 3D tooth alignment is a core problem in intelligent orthodontics, as precise tooth positioning directly affects occlusal function, facial aesthetics, and patients' quality of life \cite{ribeiro2023impact}. Given a 3D point cloud representing a maloccluded tooth arrangement, tooth alignment prediction aims to estimate the target position and orientation of each tooth to obtain the desired post-treatment arrangement.

Despite recent advances, existing learning-based methods \cite{wei2020tanet,dong2025transformer,lingchen2020iorthopredictor,11080371,li2020malocclusion,wang2022tooth,deng2024taposenet,shi2024leta,lei2024automatic,11449349} primarily predict target tooth arrangements from pre-treatment geometry, formulating tooth alignment as a static mapping from an initial tooth arrangement to a target tooth arrangement.
In clinical practice, orthodontists determine treatment intentions based on the patient's initial tooth arrangement and clinical needs. Given the same initial tooth arrangement, different treatment intentions may induce distinct tooth actions, leading to different post-treatment tooth arrangements.
Recently, DTAN \cite{11080371} explored conditional tooth alignment prediction by introducing target arch width as an explicit control variable. However, its control relies on pre-specified numerical values, whereas treatment intentions are typically expressed as high-level semantic goals. 
Rolling out post-treatment arrangements under different treatment intentions can help clinicians evaluate alternative treatment options.

\begin{figure}[!t]
    \centering
    \includegraphics[width=\columnwidth]{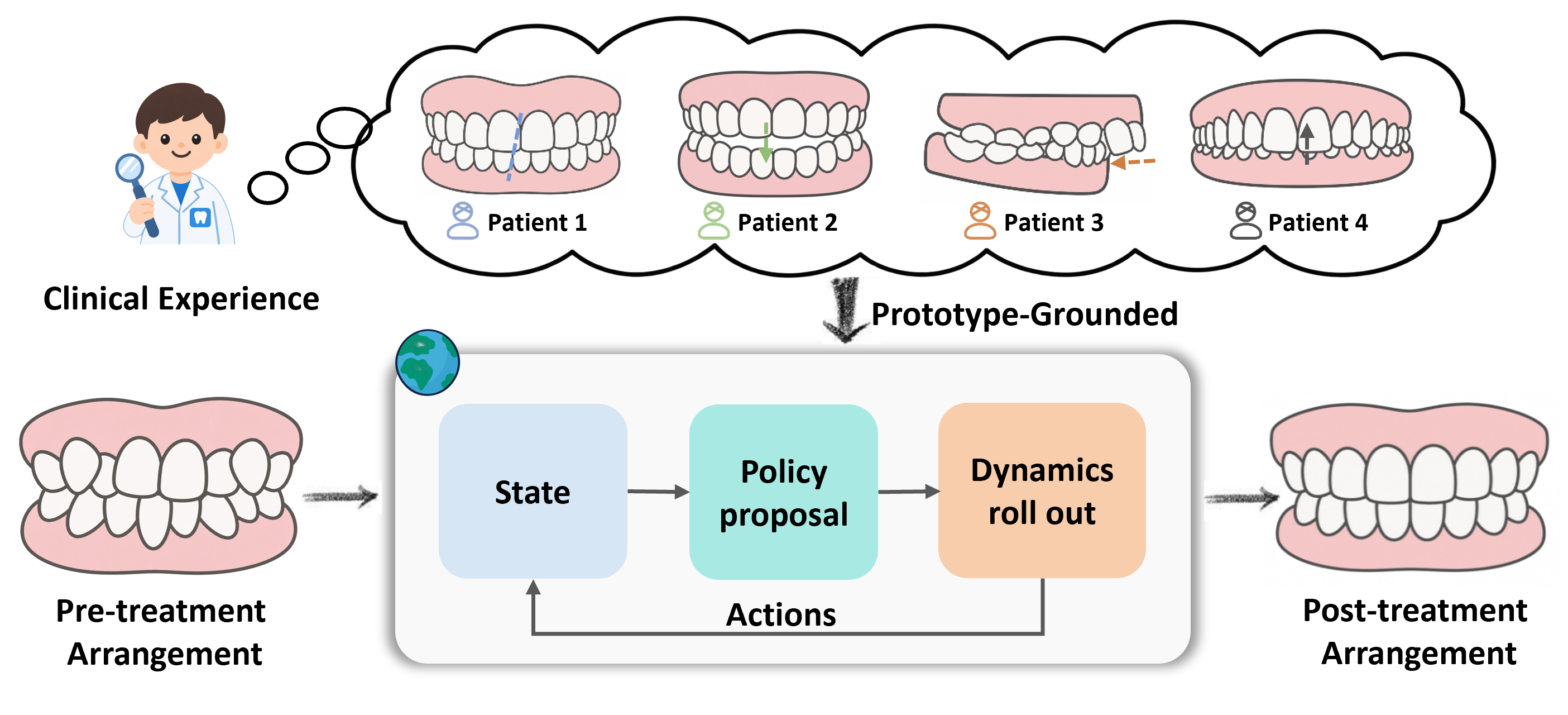}
    \vspace{-8mm}
    \caption{\textbf{Motivation.} 
     Our method leverages clinical experience embedded in historical tooth-action prototypes to translate different treatment intentions into concrete 3D tooth actions and roll out the corresponding post-treatment tooth arrangements.
     }
    \label{fig:intro}
\end{figure}

With the rapid advances in generative AI, world models (WMs) have emerged as a prominent research direction in artificial intelligence \cite{hafner2025mastering}. 
By learning environmental states, actions, and their underlying dynamics, WMs can predict and roll out future states conditioned on different actions, demonstrating considerable potential in robotics \cite{wu2023daydreamer}, autonomous driving \cite{wang2024drivedreamer, zheng2025world4drive}, and so on.
Meanwhile, WMs have attracted growing attention in the medical domain \cite{qazi2025beyond}. Research in this area has progressed from medical state representation and perceptual prediction \cite{yang2026x} to action-conditioned state transitions \cite{yue2025echoworld}, counterfactual simulation under alternative therapeutic interventions \cite{yang2025medical}, and clinical decision optimization based on simulated outcomes \cite{ding2026clarity}.
Compared with conventional medical AI methods that primarily make predictions based on current patient observations, medical world models explicitly capture the dynamic relationships between clinical interventions and patient state evolution. 
They can predict and roll out potential future states under alternative interventions before treatment is administered, thereby supporting treatment outcome assessment and clinical decision-making.

However, developing a world model for orthodontic tooth alignment poses two key challenges.
First, a semantic gap exists between treatment intentions and specific tooth actions. Treatment intentions are typically expressed as high-level and abstract semantic goals, such as arch expansion, midline improvement, overjet adjustment, and overbite adjustment, yet realizing them requires predicting the 3D actions of individual teeth. Bridging this gap to predict patient-specific tooth actions remains a fundamental challenge.
Second, tooth actions exhibit complex spatial dependencies. Individual tooth actions are jointly influenced by inter-tooth, overall dental arch, and occlusal relationships. Modeling these spatial dependencies and how local tooth actions coordinate with the evolution of the overall tooth arrangement pose another challenge.



Clinical practice offers an important insight into addressing these challenges. 
In this practice, orthodontists recall relevant treatment or action patterns from historical cases with similar clinical characteristics and adapt these experiences to the specific needs of each patient.
Inspired by this experience-based reasoning, we introduce a tooth action prototype bank that organizes historical tooth actions into reusable prototypes at individual-tooth and tooth-pair levels. As illustrated in Fig.~\ref{fig:intro}, retrieving relevant prototypes provides references for translating abstract treatment intentions into concrete 3D tooth actions.

Building upon the above considerations, we propose a prototype-grounded world model for orthodontic tooth alignment, which leverages historical tooth-action patterns to translate high-level treatment intentions into concrete tooth actions.
We formulate tooth alignment as a treatment-conditioned state transition.
Specifically, an LLM-based policy agent proposes candidate combinations of treatment intentions based on the initial tooth arrangement. For each candidate, prototype-grounded dynamics predicts target-state features using the Joint-Embedding Predictive Architecture (JEPA) \cite{assran2023self} and retrieves relevant historical actions from a tooth-action prototype bank. The bank captures complementary action patterns at two levels: individual teeth and tooth pairs, providing multi-level references for tooth action prediction. By integrating the retrieved action patterns with the predicted target-state features, the dynamics model estimates tooth-wise 6-DoF transformations to generate the corresponding post-treatment tooth arrangement. Finally, inference evaluates independently evolved candidates and selects the optimal candidate arrangement. Our main contributions are listed below:
\begin{itemize}
\item We propose a prototype-grounded world model framework for tooth alignment that enables treatment-conditioned rollouts of post-treatment arrangements.
\item We introduce a JEPA-based dynamics model that evolved latent representations of post-treatment tooth arrangements conditioned on treatment intentions and the initial tooth arrangement.
\item We design a tooth-action prototype bank with hierarchical retrieval branches to leverage historical orthodontic experience and bridge abstract treatment intentions with concrete tooth actions.

\end{itemize}

%% file: sec/2_relatedworks.tex
\section{Related Works}
\label{sec:related work}

\noindent\textbf{World models.} World models learn environment dynamics to roll out future states under different actions. In medical scenarios, they represent patient states, model clinical dynamics, and roll out future states under different clinical actions or therapeutic interventions \cite{qazi2025beyond,liu2026medical}. Early studies focus on structural representation and observation prediction. X-WIN~\cite{yang2026x} transfers 3D anatomical knowledge from CT to chest radiographs by predicting latent representations under different X-ray source rotations. EchoWorld~\cite{yue2025echoworld} models the relationship between probe movements and ultrasound observations, enabling future observation prediction and probe guidance.
Recent studies extend medical world models toward intervention-conditioned outcome prediction and treatment planning. MeWM~\cite{yang2025medical} simulates post-treatment tumor states under candidate interventions and evaluates outcomes through survival prediction, enabling counterfactual treatment comparison. CLARITY~\cite{ding2026clarity} further models multi-step disease trajectories. Despite these advances, ensuring clinical credibility and traceability remains challenging. Our work further explores a prototype-grounded world model in digital orthodontics.

\begin{figure*}[!t]
    \centering
    \includegraphics[width=\textwidth]{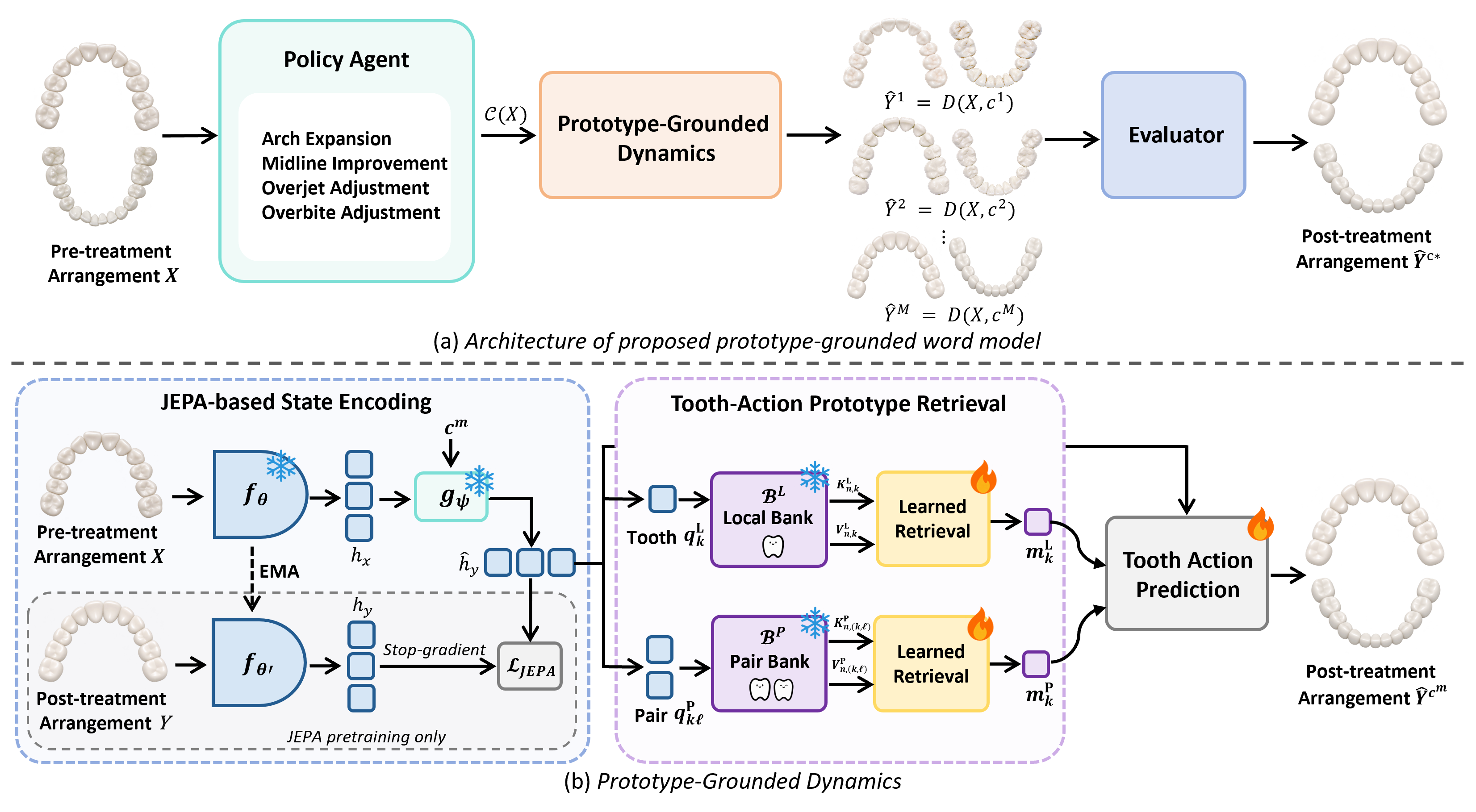}
    \vspace{-8mm}
    \caption{Overview of our framework. We formulate tooth alignment as treatment-conditioned state transitions from an initial tooth arrangement to alternative post-treatment arrangements under different treatment intentions. An LLM Agent proposes candidate treatment intents, prototype-grounded dynamics predicts the corresponding tooth alignments, and a learned evaluator selects the optimal treatment intents and post-treatment alignment.}
    \label{fig:pipeline}
    \label{fig}
    \vspace{-1mm}
\end{figure*}

\noindent\textbf{Learning-based tooth alignment.} Existing methods predict post-treatment tooth arrangements from pretreatment dentition, typically estimating per-tooth rigid transformations from 3D dental point clouds \cite{wei2020tanet,dong2025transformer,lingchen2020iorthopredictor,11080371,li2020malocclusion,wang2022tooth,deng2024taposenet,shi2024leta,lei2024automatic,11449349}. Early methods, including TANet \cite{wei2020tanet}, TAligNet \cite{lingchen2020iorthopredictor}, and PSTN \cite{li2020malocclusion}, focus on per-tooth feature extraction and inter-tooth relationships. Later studies incorporate anatomical priors and graph reasoning, while exploring diffusion-based transformation modeling (TADPM) \cite{lei2024automatic}, latent representation learning (LETA) \cite{shi2024leta}, and arch-aware Transformers (STTAlign) \cite{dong2025transformer}. DTAN \cite{11080371} further introduces arch width as a control variable for conditional tooth arrangement. Despite their promising performance, existing methods primarily focus on predicting target tooth arrangements. 
However, orthodontic treatment planning requires anticipating the outcomes of different treatment intentions before treatment. Motivated by this, we propose a world model that predicts alternative post-treatment tooth arrangements under different treatment intentions, helping clinicians evaluate and compare potential treatment options.

%% file: sec/3_method.tex
\section{Method}
\label{sec:method}


\noindent\textbf{Overview.} 
In clinical orthodontics, different treatment intentions can lead to different tooth arrangements. 
While experienced orthodontists can naturally translate abstract treatment intentions into specific tooth actions by drawing on their clinical experience, it remains difficult for AI algorithms to do so.
To address this challenge, we propose a prototype-grounded world model that leverages historical tooth actions to roll out post-treatment arrangements and guide treatment planning.
As shown in Fig.~\ref{fig}, our framework takes the initial 3D tooth arrangement $X=\{\mathcal{P}_k \mid k \in \mathcal{K}\}$ as input, rolls out tooth actions to predict the corresponding post-treatment tooth arrangement, and identifies the most suitable treatment plan. Here, $\mathcal{K}$ denotes the set of tooth labels defined by the FDI two-digit notation \cite{turp1995designating}, and $\mathcal{P}_k \in \mathbb{R}^{N_k \times 3}$ represents the point cloud of tooth $k$. 

Specifically, the state-of-the-art LLM agent policy interprets the initial tooth geometry to formulate plausible treatment conditions based on predefined treatment intentions. To explore these alternatives, the prototype-grounded dynamics retrieves relevant historical tooth actions from the tooth-action prototype bank and evolves the post-treatment tooth arrangement under each condition. Finally, inference employs a learned evaluator to assess the rolled-out post-treatment tooth arrangements under different treatment conditions, thereby identifying the best treatment plan.

\subsection{Policy Agent}
\label{sec:policy}
Large language models (LLMs) \cite{kim2024mdagents,hao2025oralgpt-omni,ferber2026towards,fan2026oralgpt-plus} have emerged as promising tools for integrating clinical information and supporting treatment planning. Building on these capabilities, we adopt GPT-6 Astra \cite{gpt6astra} as the policy agent $\pi_{\mathrm{LLM}}$ to generate plausible treatment intention combinations from geometric perception and explore alternative treatment plans.
We define a treatment intention space, which encompasses four spatial relationships of the tooth arrangement. Specifically, \textit{arch expansion} adjusts the transverse width of the dental arch, \textit{midline improvement} reduces the discrepancy between the upper and lower dental midlines, \textit{overjet adjustment} modifies the sagittal relationship between the upper and lower incisors, and \textit{overbite adjustment} regulates their vertical overlap.

Given the initial 3D tooth arrangement $X$, the policy agent generates $M$ distinct candidate treatment intention combinations. Each candidate is represented as $c\in\{0,1\}^4$, where $c_j=1$ indicates that the $j$-th treatment intention is selected, and $c_j=0$ indicates otherwise. 
The candidate set is defined as:
\begin{equation}
    \mathcal{C}(X)=\{c^{1},\ldots,c^{M}\}
    \label{eq:policy_candidates}
\end{equation}
where $\mathcal{C}$ denotes all possible treatment-intention 
combinations, and $\mathcal{C}(X)\subseteq\mathcal{C}$ is the 
set of $M$ candidates generated for case $X$.
The generation process follows prompting templates informed by orthodontic clinical assessment principles to promote the clinical plausibility of candidate treatment plans. Detailed examples are included in supplement.

\subsection{Prototype-Grounded Dynamics}
Given the initial tooth arrangement $X$ and treatment intentions $c$, our dynamics model combines JEPA-predicted state features with retrieved tooth-action prototypes to estimate tooth-wise actions and roll out corresponding post-treatment arrangements.

\noindent\textbf{JEPA-Based State Encoding.}
Our world model is based on the joint-embedding predictive architecture (JEPA) \cite{assran2025v}, which learns the relationship between initial and post-treatment dental states by predicting target representations in latent feature space. Our architecture consists of a context encoder $f_\theta$, a target encoder $f_{\theta'}$, and a condition-aware predictor $g_\psi$.
The context encoder $f_\theta$ employs PointNet \cite{qi2017pointnet} to extract tooth-wise geometric features, followed by a Transformer \cite{vaswani2017attention} to model inter-tooth spatial relationships using centroid coordinates and tooth identity embeddings. Missing teeth are handled through attention masking.

Given the initial arrangement $X$, ground-truth post-treatment arrangement $Y$, and treatment intentions $c$, the context and target encoders extract their respective state features, while the predictor estimates the target-state features conditioned on the initial state and treatment intentions:
\begin{equation}
h_x=f_\theta(X),\quad
h_y=f_{\theta'}(Y),\quad
\hat h_y=g_\psi(h_x,c)
\label{eq:dynamics_jepa}
\end{equation}
where $h_x,h_y,\hat h_y\in\mathbb R^{|\mathcal K|\times d}$ and $d$ is the feature dimension. JEPA learns treatment-conditioned state transitions by minimizing the discrepancy between predicted and target representations:
\begin{equation}
\mathcal L_{\mathrm{JEPA}}
=
D(h_y,\hat h_y)
=
D\left(
f_{\theta'}(Y),
g_\psi(f_\theta(X),c)
\right)
\label{eq:dynamics_jepa_loss}
\end{equation}
where $D$ denotes a feature distance function. The target encoder $f_{\theta'}$ is updated as an exponential moving average (EMA) of the context encoder $f_\theta$ to stabilize target representations.

\begin{figure}[t]
    \centering
    \includegraphics[width=\columnwidth]{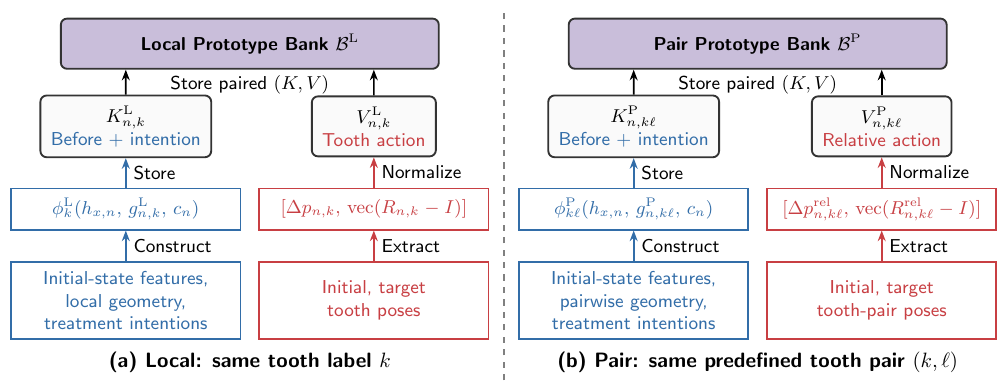}
    \vspace{-8mm}
    \caption{Construction of the tooth-action prototype banks.}
    \label{fig:bank_construction}
    \vspace{-2mm}
\end{figure}

\noindent\textbf{Tooth-action Prototype Retrieval.}
To incorporate tooth-action patterns from historical orthodontic cases, we construct a tooth-action prototype bank using initial geometry, treatment intentions,
and observed tooth actions from training cases.
As shown in Fig.~\ref{fig:bank_construction}, the bank comprises two parallel branches: the local branch retrieves historical actions for the same tooth label $k$, while
the pair branch retrieves historical relative actions for the same predefined tooth pair $(k,\ell)$, including adjacent teeth along the dental arches and bilateral tooth pairs.

For each branch, the queries are constructed as follows:
\begin{equation}
q_k^{\mathrm L}
=\phi_k^{\mathrm L}(h_x,g_k^{\mathrm L},c),
\qquad
q_{k\ell}^{\mathrm P}
=\phi_{k\ell}^{\mathrm P}(h_x,g_{k\ell}^{\mathrm P},c)
\label{eq:dynamics_query}
\end{equation}
where $\mathrm L$ and $\mathrm P$ denote the local and pair
branches. The vectors $g_k^{\mathrm L}$ and $g_{k\ell}^{\mathrm P}$
are the local and pairwise geometric descriptors, respectively,
and $\phi$ concatenates the relevant initial-state features,
geometric descriptors, and treatment intentions into queries.
Historical keys are constructed in the same way as the queries for each case $n$, with observed tooth actions encoded as values.
More details on the construction are provided in the
supplementary material.

We adopt a modern Hopfield associative-memory perspective \cite{ramsauer2021iclr-hopfield} for prototype retrieval, matching queries formed from the current pretreatment geometry and treatment intentions against stored prototype keys to retrieve associated historical tooth-action features:
\begin{equation}
m_k^{\mathrm L}
=\operatorname{Hopfield}(q_k^{\mathrm L},\mathcal B^{\mathrm L}),
\quad
m_{k\ell}^{\mathrm P}
=\operatorname{Hopfield}(q_{k\ell}^{\mathrm P},\mathcal B^{\mathrm P})
\label{eq:dynamics_hopfield}
\end{equation}
where $\mathcal B^{\mathrm L}$ and $\mathcal B^{\mathrm P}$
denote the local and pair prototype banks, respectively.
The retrieved features $m_k^{\mathrm L}$ and
$m_{k\ell}^{\mathrm P}$ represent historical tooth actions
and relative tooth-pair action features, respectively.
Hopfield retrieval computes association weights between queries and historical keys to aggregate the corresponding action values, excluding the query case during training.
The multi-head outputs are projected to obtain local and pair action representations.

\noindent\textbf{Prototype-Grounded Tooth Action Prediction.}
The retrieved action representations are first organized into tooth-wise features. The local features correspond to individual tooth positions, and pair feature $m_k^{\mathrm{P}}$ is obtained by averaging the retrieved pair features $m_{k\ell}^{\mathrm{P}}$ over all valid tooth pairs involving tooth $k$.

We then fuse the predicted target-state features $\hat h_y$ with the two action representations:
\begin{equation}
u_k = W_f[\hat h_{y,k}; m_k^{\mathrm L}; m_{k}^{\mathrm P}] + e_k^{\mathrm{tooth}} + e_k^{\mathrm{jaw}}
\label{eq:dynamics_fusion}
\end{equation}
where $W_f$ is a learnable linear projection, $[\cdot;\cdot]$ denotes feature concatenation, and $e_k^{\mathrm{tooth}}$ and $e_k^{\mathrm{jaw}}$ are the tooth identity and jaw embeddings, respectively. The fused tooth-wise features are processed by a four-layer Transformer to model inter-tooth interactions, yielding features $\hat u_k$.

Finally, LayerNorm and a linear layer predict the centroid displacement $\Delta\hat p_k$ and six-dimensional rotation residual $\delta\hat r_k$ for each tooth:
\begin{equation}
(\Delta\hat p_k,\delta\hat r_k)
=\operatorname{Linear}(\operatorname{LN}(\hat u_k))
\label{eq:dynamics_pose}
\end{equation}
The predicted rotation matrix is obtained as
$\hat R_k=\operatorname{Rot6D}(r_{\mathrm{id}}+\delta\hat r_k)$, where $r_{\mathrm{id}}$ denotes the six-dimensional representation of the identity rotation.

The predicted rigid transformations are applied to the initial tooth point clouds to obtain the post-treatment tooth arrangement:
\begin{equation}
\hat Y^c
=
\left\{
(\mathcal P_k-p_k)\hat R_k
+p_k+\Delta\hat p_k
\;\middle|\;
k\in\mathcal K
\right\}
\label{eq:dynamics_output}
\end{equation}
\vspace{-1mm}
where $\mathcal P_k$ denotes the initial point cloud of tooth $k$, $p_k$ is its centroid, and $\hat R_k$ and $\Delta\hat p_k$ are the predicted rotation matrix and translation vector, respectively.

\subsection{Candidate Evaluation}
\label{sec:counterfactual}

Given the candidate treatment intention set $\mathcal{C}(X)$ generated by the policy agent, our world model independently rolls out the post-treatment tooth arrangement $\hat Y^c$ for each candidate $c$ from the same initial arrangement $X$. The evaluator estimates the ADD error $\hat e_c$ of each rolled-out arrangement and selects the treatment intention and corresponding tooth arrangement with the lowest predicted error:
\begin{equation}
c^{*}=\arg\min_{c\in\mathcal{C}(X)}\hat e_c,
\qquad
\hat Y^{*}=\hat Y^{c^{*}}
\label{eq:counterfactual_selection}
\vspace{-2mm}
\end{equation}

In addition, our framework supports clinician-in-the-loop interaction during the rollout. Clinicians can review the predicted treatment rollouts and revise the corresponding treatment decisions. The revised decisions are then fed back into the dynamics model to generate updated post-treatment tooth arrangements.

\subsection{Training Objectives}

Our framework is trained in three stages: JEPA pre-training, prototype-grounded dynamics training, and evaluator training. JEPA learns treatment-conditioned state representations through $\mathcal{L}_{\mathrm{JEPA}}$. The dynamics model leverages these representations and historical action prototypes to predict tooth actions, while the evaluator learns to estimate the prediction error of rolled-out arrangement.

The dynamics model is optimized using geometric reconstruction
and tooth-wise pose losses:
\begin{equation}
\mathcal{L}_{\mathrm{dyn}}
=
\lambda_{a}\mathcal{L}_{\mathrm{ADD}}
+
\lambda_{t}
\mathcal{L}_{\mathrm{t}}
+
\lambda_{r}\mathcal{L}_{\mathrm{R}}
\label{eq:loss_dynamics}
\end{equation}
where $\mathcal{L}_{\mathrm{ADD}}$ measures the mean point-wise
distance \cite{yuan2018pcn} between the predicted tooth
arrangement $\hat Y^c$ and the ground-truth arrangement $Y$.
$\mathcal{L}_{\mathrm{t}}$ and $\mathcal{L}_{\mathrm{R}}$
supervise the predicted tooth-wise translation vectors and
six-dimensional rotation vectors, respectively.

The evaluator is trained using tooth arrangements rolled-out by the dynamics model. We consider all treatment intentions and supervise the evaluator using the actual ADD of each rolled-out arrangement:
\begin{equation}
\small
\mathcal{L}_{\mathrm{eval}}
=
\mathbb{E}_{(X,Y)\sim\mathcal{D}_{\mathrm{train}}}
\left[
\frac{1}{|\mathcal{C}|}
\sum_{c\in\mathcal{C}}
\left(
\hat e_{c}
-
\operatorname{ADD}(\hat Y^{c},Y)
\right)^2
\right]
\label{eq:policy_eval_loss}
\end{equation}
where $\hat Y^{c}$ is the rolled-out tooth arrangement under condition $c$, and $\hat e_{c}$ is the evaluator's predicted ADD.

%% file: sec/4_exper.tex
\section{Experiments}
\label{sec:experiment}

\subsection{Experimental Setup}
\noindent\textbf{Dataset.}
To investigate treatment-conditioned tooth alignment prediction, we collected a clinical orthodontic dataset comprising 1,831 cases from real-world clinical practice. Each case contains paired 3D dental models of the pre-/post treatment tooth alignments, together with corresponding treatment records. The dataset includes adult and adolescent patients and covers a wide range of orthodontic conditions, such as dental crowding, spacing, deep overbite, open bite, crossbite, and missing teeth. This diversity reflects the complexity of real-world orthodontic cases and provides varied initial dental configurations and treatment objectives. 
From the clinical records, we extract four common treatment intentions, including arch expansion, midline improvement, overjet adjustment, and overbite adjustment. These treatment intentions characterize different treatment strategies for modeling tooth movements under varying clinical interventions. In our experiments, the dataset is divided into training, validation, and test sets at a ratio of 8:1:1 at the case level. The dataset has received ethical approval and will be publicly available. 

\begin{figure*}[!t]
    \centering
    \includegraphics[width=\textwidth]{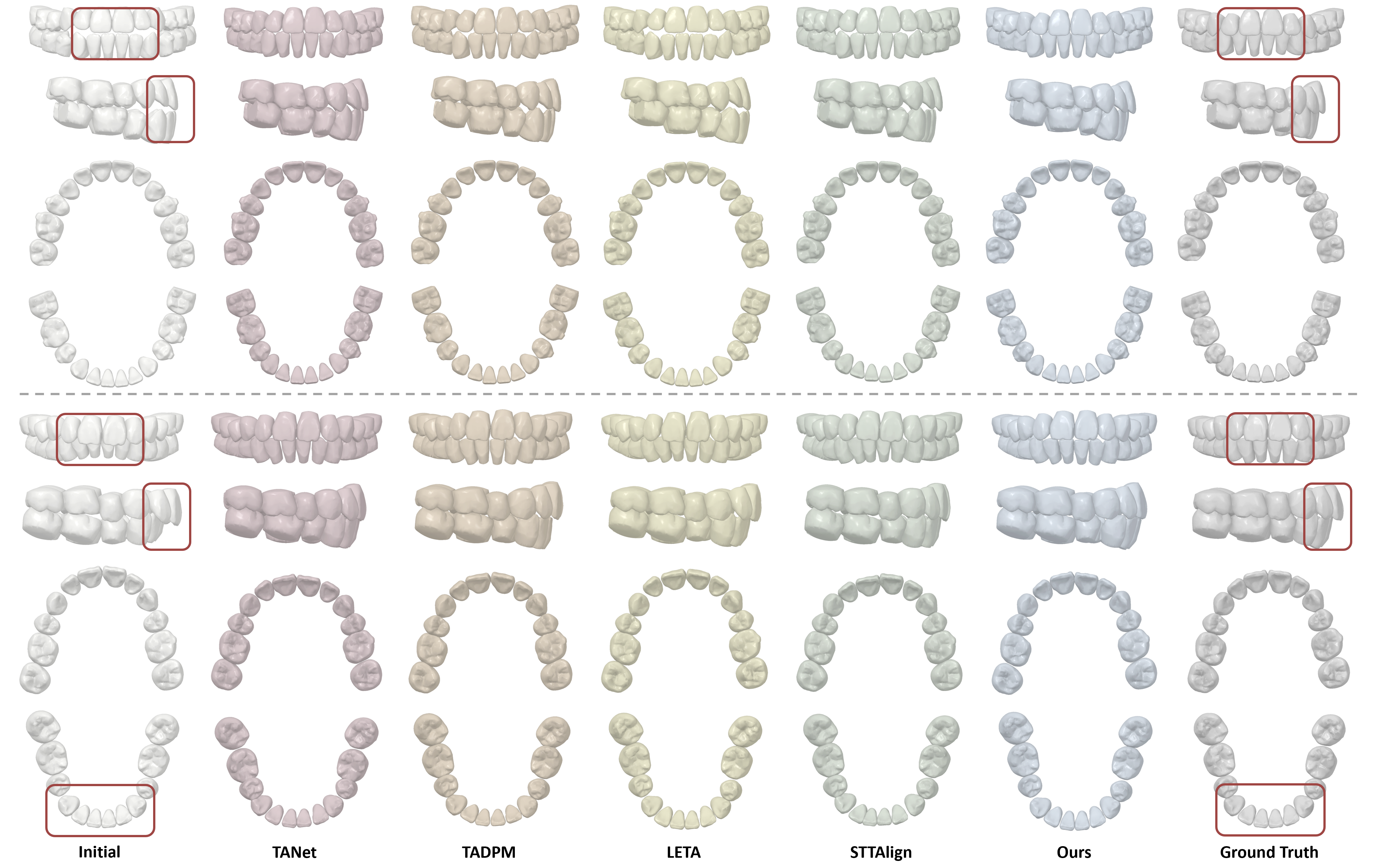}
    \vspace{-7mm}
    \caption{Qualitative comparison of tooth arrangement predictions across different methods. Each case is presented from frontal, side, upper, and lower views. Red boxes highlight specific teeth for detailed comparison.}
    \label{fig:compare}
\end{figure*}

\noindent\textbf{Training details.}
Our framework is implemented in PyTorch. Each tooth is represented by 512 points, with up to 32 tooth positions per dentition. The tooth-wise Transformer consists of four layers with four attention heads and a feature dimension of 128.
Following JEPA pre-training, we train the prototype retrieval and tooth-action prediction modules for 200 epochs on two NVIDIA RTX 3090 GPUs. The evaluator is a two-layer MLP with a hidden dimension of 64, trained for six epochs using all $2^4=16$ binary treatment intention combinations per case and their corresponding ADD supervision. Both stages use AdamW with a batch size of 32. The learning rates are $10^{-4}$ and $10^{-3}$, with weight decays of $0.05$ and $0.01$, respectively.
The number of candidate treatment intentions $M$ is set to 3.
The loss weights $\lambda_a$, $\lambda_t$, and $\lambda_r$ are set to $1$, $1$, and $10$, respectively.

\subsection{Metrics}
Following previous work \cite{wei2020tanet, wang2022tooth, lei2024automatic}, we evaluate our method using four standard metrics: Average Distance of Model (ADD), Procrustes Analysis ADD (PA-ADD), Cosine Similarity Accuracy (CSA), and Mean Error of Rotation (ME-ROT). These metrics primarily focus on evaluating geometric reconstruction and pose prediction accuracy in terms of point-wise alignment error, geometric error after rigid registration, transformation consistency, and rotational error, respectively.

To further evaluate treatment intention-related outcomes, we introduce four metrics corresponding to the treatment intents \cite{hong2016improvement, lang2025validation}. Specifically, arch-width mean absolute error (Width-MAE) measures discrepancies in arch width between predicted and target arrangements; midline mean absolute error (Midline-MAE) quantifies errors in the transverse offset between the upper and lower dental midlines; overjet mean absolute error (OJ-MAE) and overbite mean absolute error (OB-MAE) measure errors in the horizontal and vertical relationships between the upper and lower incisors, respectively. 

\begin{figure*}[!t]
    \centering
    \includegraphics[width=\textwidth]{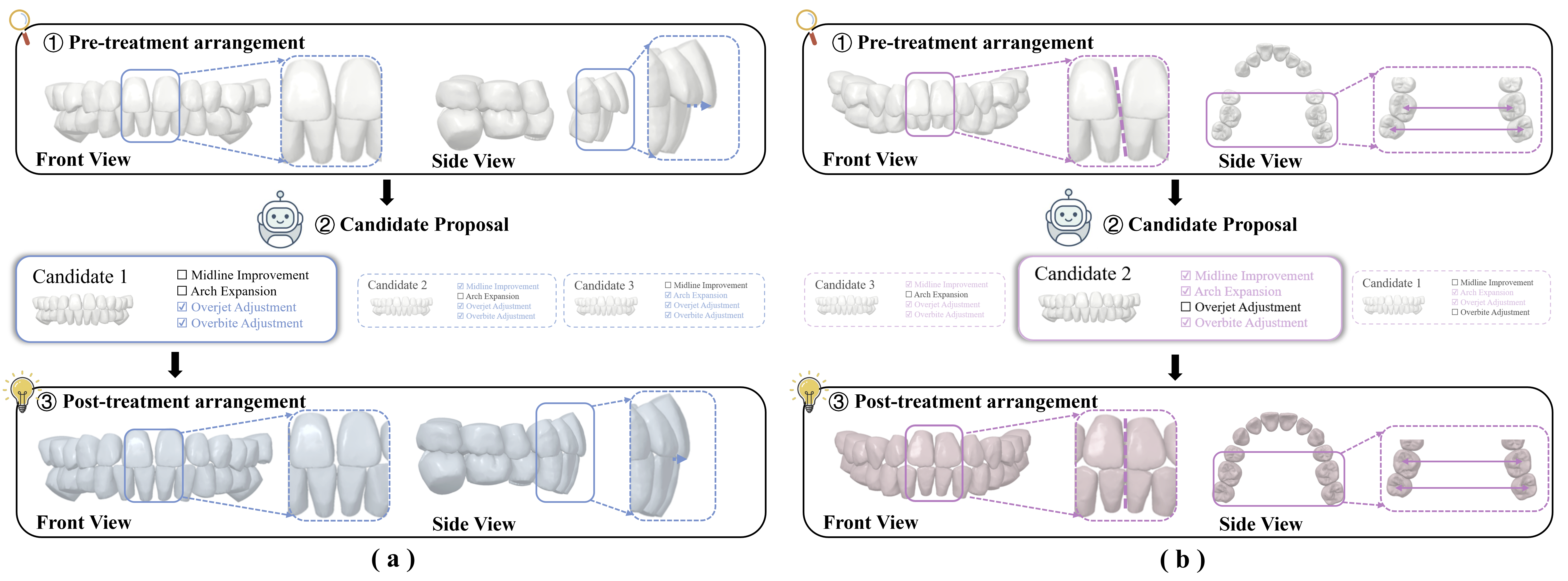}
    \vspace{-8mm}
\caption{Rollout process of the proposed method. Given an initial 3D tooth arrangement, our method generates multiple candidate treatment policies, rolls out the corresponding post-treatment tooth arrangements, and selects the candidate with the optimal predicted alignment.
}
    \label{fig:results}
\end{figure*}

\subsection{Comparisons}
Since no existing tooth alignment method explicitly incorporates high-level treatment intentions, we compare our method with representative tooth arrangement prediction methods, including TANet \cite{wei2020tanet}, LETA \cite{shi2024leta}, TADPM \cite{lei2024automatic} and STTAlign \cite{dong2025transformer}.
All methods are evaluated on the same test set using consistent evaluation metrics.

In addition, we evaluate four configurations of our world model to investigate the contributions of its main components and the effects of different treatment-intention sources. Specifically, we consider four settings: Geometry-only uses initial geometry without treatment-intention conditioning or prototype retrieval. Agent (w/o Eval) uses Policy Agent-generated treatment intentions without evaluator-based selection. Agent selects among three agent-generated proposals using the evaluator. Given Intents uses clinician-provided treatment intentions as a performance reference.

\noindent\textbf{Quantitative comparisons.}
As shown in Table~\ref{tab:model_comparison}, our method outperforms all existing tooth arrangement prediction methods across all four metrics. Notably, Geometry-only achieves better results than all existing methods, validating the effectiveness of our JEPA-based dynamics model.
Without clinician-provided treatment intentions, Ours (Agent) achieves the best performance across all four metrics, reducing ADD and PA-ADD by 14.68\% and 22.28\% compared with TADPM, respectively. Its improvements over Geometry-only highlight the benefits of the intention-conditioned, prototype-grounded inference pipeline. Moreover, its gains over Ours (Agent, w/o Eval) demonstrate the effectiveness of the Evaluator in assessing and selecting candidate rollouts.
With clinician-provided treatment intentions, Ours (Given Intents) achieves the best results on three metrics and outperforms all existing methods on all four, providing a performance reference for our world model under clinician-provided intentions. This further demonstrates the ability of prototype-grounded dynamics to translate treatment intentions into tooth-wise actions and accurately roll out post-treatment tooth arrangements.

\begin{table}[!t]
\centering
\caption{Comparison with tooth alignment methods under different treatment intention settings.}
\label{tab:model_comparison}
\footnotesize
\setlength{\tabcolsep}{3pt}
\renewcommand{\arraystretch}{1.08}
\resizebox{\columnwidth}{!}{%
\begin{tabular}{@{}lcccc@{}}
\toprule
\textbf{Method} &
\textbf{ADD} $\downarrow$ &
\textbf{CSA} $\uparrow$ &
\textbf{ME-ROT} $\downarrow$ &
\textbf{PA-ADD} $\downarrow$ \\
\midrule
\multicolumn{5}{@{}l}{\textit{Without clinician-provided treatment intentions}} \\
TANet    & 1.2227 & 0.9462 & 4.5810 & 1.0864 \\
LETA     & 1.5657 & 0.9217 & 4.5065 & 1.5086 \\
STTAlign & 1.1745 & 0.9515 & 4.5151 & 1.0765 \\
TADPM    & 1.0356 & 0.9289 & 4.3868 & 1.0305 \\
\midrule
Ours (Geometry-only)
& 0.9034 & 0.9712 & 3.8606 & 0.8256 \\
\shortstack[l]{Ours (Agent, w/o Eval)}
& 0.9090 & 0.9713 & 3.8209 & 0.8288 \\
Ours (Agent)
& 0.8836 & 0.9728 & \textbf{3.8181} & 0.8009 \\
\midrule
\multicolumn{5}{@{}l}{\textit{With clinician-provided treatment intentions}} \\
\textbf{Ours (Given Intents)}
& \textbf{0.8786} & \textbf{0.9732}
& 3.8184 & \textbf{0.7996} \\
\bottomrule
\end{tabular}%
}
\end{table}



\noindent\textbf{Qualitative comparisons.}
Fig.~\ref{fig:compare} presents qualitative comparisons of different methods on two representative cases from frontal, lateral, and occlusal views. Competing methods exhibit deviations in anterior tooth positions and inclinations, interarch relationships (overjet and overbite), and interproximal spacing. They also show reduced accuracy in recovering dental arch width and overall arch morphology. In contrast, our method better reproduces individual tooth poses, achieves closer agreement with the ground truth in overjet and overbite, and preserves more consistent inter-tooth relationships and overall dental arch morphology.

Fig.~\ref{fig:results} further illustrates representative post-treatment tooth arrangements under different treatment intentions. Given the same initial tooth arrangement, the policy agent evaluates multiple candidate proposals and selects different final policies according to the specified treatment intentions. In Fig.~\ref{fig:results}(a), the selected policy focuses on overjet and overbite adjustments, primarily modifying the positions and inclinations of the anterior teeth. In Fig.~\ref{fig:results}(b), the selected policy combines midline improvement and arch expansion with overbite adjustment, resulting in improved dental midline alignment and increased transverse arch width. These results demonstrate that our model translates different treatment intentions into corresponding tooth actions and coherent post-treatment tooth arrangements.




\begin{table}[t]
\centering
\caption{Ablation study on treatment intentions (Trea) and historical
action prototypes (Proto).
}
\label{tab:ablation_condition_prototype}
\small
\setlength{\tabcolsep}{8pt}
\renewcommand{\arraystretch}{1.1}
\resizebox{\columnwidth}{!}{%
\begin{tabular}{cccccccc}
\toprule
Trea & Proto &
ADD $\downarrow$ &
PA-ADD $\downarrow$ &
Width $\downarrow$ &
Midline $\downarrow$ &
OJ $\downarrow$ &
OB $\downarrow$ \\
\midrule
\xmark & \xmark & 0.9034 & 0.8256 & 0.6767 & 0.4229 & 0.7660 & 0.5831 \\
\cmark & \xmark & 0.8963 & 0.8173 & 0.5590 & 0.4443 & 0.7598 & 0.5789 \\
\cmark & \cmark &
\textbf{0.8786} & \textbf{0.7996} & \textbf{0.5583} & \textbf{0.4090} & \textbf{0.7504} & \textbf{0.4978} \\
\bottomrule
\end{tabular}%
}
\end{table}

\subsection{Ablation Study}
The prototype-grounded dynamics model translates treatment intentions into tooth actions using tooth-action prototypes. Since both capabilities are realized by this model, we conduct ablations on it to assess the effectiveness of treatment-intention conditioning and the prototype bank.

\noindent\textbf{Effect of treatment intentions and prototype-grounded.}
As shown in Table~\ref{tab:ablation_condition_prototype}, we conduct a progressive ablation study to examine the effects of treatment intentions and historical tooth-action prototypes on prediction performance. All variants share the same geometric inputs, prediction decoder, loss functions, and training settings. Starting from the geometry-only baseline, we first introduce treatment intentions without prototype retrieval, followed by incorporating historical action prototypes while keeping the remaining settings unchanged.
Introducing treatment intentions reduces the width error from 0.6767 to 0.5590, achieving a 17.39\% improvement. Meanwhile, the overjet error slightly decreases from 0.7660 to 0.7598. These results indicate that treatment intentions effectively guide treatment-related geometric adjustments, particularly in transverse arch width, while providing limited guidance for precise inter-tooth spatial relationships.

Incorporating action prototypes further reduces ADD and PA-ADD to 0.8786 and 0.7996, respectively. Compared with the condition-only variant, the midline, overjet, and overbite errors decrease by 7.95\%, 1.24\%, and 14.01\%, respectively. In particular, the overjet error decreases from 0.7598 to 0.7504, outperforming the geometry-only baseline. These improvements suggest that historical action prototypes provide tooth-wise action references that facilitate the translation of abstract treatment intentions into more precise spatial adjustments.
Overall, the full model achieves the best performance on all six metrics, improving both overall tooth arrangement accuracy and clinically relevant inter-tooth relationships.

\begin{table}[t]
\centering
\caption{Ablation study of the Tooth-action Prototype Retrieval and Bank.}
\label{tab:ablation_prototype_bank}
\small
\setlength{\tabcolsep}{3pt}
\renewcommand{\arraystretch}{1.08}
\resizebox{\columnwidth}{!}{%
\begin{tabular}{@{}lcccccc@{}}
\toprule
Method &
ADD $\downarrow$ &
PA-ADD $\downarrow$ &
Width $\downarrow$ &
Midline $\downarrow$ &
OJ $\downarrow$ &
OB $\downarrow$ \\
\midrule
\multicolumn{7}{@{}l}{\textit{Prototype Association}} \\
Zero & 1.0251 & 0.9396 & 0.6130 & 0.5255 & 0.9095 & 0.9482 \\
Mismatched & 0.9958 & 0.9125 & 0.5995 & 0.5025 & 0.8810 & 0.8903 \\
\midrule
\multicolumn{7}{@{}l}{\textit{Retrieval Branches}} \\
w/o Local & 0.8903 & 0.8109 & 0.5670 & 0.4253 & 0.7578 & 0.5307 \\
w/o Pair & 0.8793 & 0.7997 & 0.5660 & 0.4105 & 0.7593 & 0.5034 \\
\midrule
\textbf{Ours } &
\textbf{0.8786} & \textbf{0.7996} &
\textbf{0.5583} & \textbf{0.4090} &
\textbf{0.7504} & \textbf{0.4978} \\
\bottomrule
\end{tabular}%
}
\end{table}

\noindent\textbf{Effect of the tooth-action prototype retrieval.}
To further examine the effectiveness of the tooth-action prototype retrieval, we investigate prototype associations, retrieval branches, and case-level predictions.
We first examine the role of historical action associations. Table~\ref{tab:ablation_prototype_bank} reports interventions with the dynamics model and query conditions fixed. We compare standard retrieval, zeroed prototype features, and mismatched historical action values. For the mismatched setting, action values are jointly permuted across bank entries with identical validity masks, while retrieval keys and masks remain unchanged. Results are averaged over three fixed permutations.
Standard retrieval achieves the best performance across all six metrics. Compared with mismatched retrieval, it reduces ADD and PA-ADD by 11.77\% and 12.37\%, respectively, while also improving all four geometric metrics. These results highlight the importance of preserving the associations between historical action values and their corresponding retrieval keys.
We further investigate the retrieval architecture through branch-wise ablations. We compare the full model with variants that individually remove the Local and Pair branches. Removing the Local branch increases the errors across all six metrics by 0.99\%-6.61\%, while removing the Pair branch leads to smaller but consistent increases of 0.01\%-1.38\%. These results demonstrate the complementary contributions of the Local and Pair branches, with the Local branch having a more pronounced impact.

\subsection{User Study}
To evaluate the potential of our world model for clinical decision support, we conduct a pilot user study involving 10 test cases, two orthodontists, and two senior orthodontic experts. The experts establish consensus decisions as the gold standard. The orthodontists first specify four treatment decisions based on the initial tooth arrangement, then review the predicted treatment rollouts and revise their decisions through a clinician-in-the-loop process. Agreement with the gold-standard decisions increases from 75.68\% to 81.08\%, yielding a gain of 5.41\%. This result provides preliminary evidence that our world model can assist clinicians in refining their treatment decisions through predicted treatment rollouts.
We further evaluate the rolled-out post-treatment tooth arrangements using a five-point scale across six aspects: consistency between textual treatment decisions and corresponding tooth movements, tooth arrangement, occlusal relationships, arch form, tooth axial inclination, and overall clinical conformity. The mean scores are 4.85, 4.35, 4.55, 4.73, 4.45, and 4.25, respectively, with corresponding proportions of ratings of 4 or higher of 97.5\%, 97.5\%, 97.5\%, 95.0\%, 97.5\%, and 85.0\%. These results further indicate favorable clinical assessments.

%% file: sec/5_conclusion.tex
\section{Conclusion}
\label{sec:conclusion}
In this paper, we present a prototype-grounded world model framework for tooth alignment, enabling treatment-conditioned state transition prediction and counterfactual rollouts of alignment outcomes under alternative clinical intents. By leveraging historical tooth action prototypes, our framework bridges high-level treatment intentions and tooth-level geometric transformations, while providing traceable, experience-based evidence for clinical interpretation. This work represents a step toward transitioning from geometry-driven single-outcome prediction to treatment-aware rollouts of alternative orthodontic plans.

\noindent\textbf{Limitation and future work.} Despite these advances, the current framework does not fully account for complex clinical factors, such as medical imaging and biomechanical constraints, while clinical evaluation remains preliminary. Future work will incorporate richer multimodal clinical information and conduct large-scale, prospective, multi-center studies to further validate its clinical applicability.

%% file: sec/X_suppl.tex
\clearpage
\maketitlesupplementary
\setcounter{section}{0}
\renewcommand{\thesection}{\Alph{section}}
\renewcommand{\thesubsection}{\thesection.\arabic{subsection}}

\counterwithout{figure}{section}
\counterwithout{table}{section}
\setcounter{figure}{0}
\setcounter{table}{0}
\renewcommand{\thefigure}{\Alph{figure}}
\renewcommand{\thetable}{\Alph{table}}

\providecommand{\cmark}{\ding{51}}
\providecommand{\xmark}{\ding{55}}

\section{Details of the Policy Agent}
\label{sec:supp_policy}
\noindent\textbf{Geometric observations.}
The Policy Agent observes the initial 3D tooth arrangement using tooth centroids, FDI labels, and tooth-presence information. Bilateral distances at the canine, first-premolar, and first-molar positions characterize arch width, while the transverse offset between upper and lower central-incisor midpoints represents dental midline discrepancy. To describe incisor relationships, we estimate an anatomical frame from the posterior centroids and identify surface landmarks on the upper and lower central incisors. Their sagittal and vertical displacements provide geometric proxies for overjet and overbite. Missing teeth and measurement uncertainty are considered when interpreting these geometric observations.

\noindent\textbf{Prompting.}
The prompt guides GPT-6 Astra to propose $M$ distinct treatment-intention combinations from the initial geometry, considering arch expansion, midline improvement, overjet adjustment, and overbite adjustment. Each candidate is represented as a four-dimensional binary vector. Figure~\ref{fig:supp_prompt} presents the condensed task instructions.

\begin{figure}[h]
\centering
\begingroup
\setlength{\fboxsep}{5pt}
\setlength{\fboxrule}{0.45pt}
\fcolorbox{black}{gray!5}{%
\begin{minipage}{\dimexpr\columnwidth-2\fboxsep-2\fboxrule\relax}
\fontsize{7.6}{9.2}\selectfont
\ttfamily\raggedright
\setlength{\parindent}{0pt}

\textcolor{blue!75!black}{\bfseries Input:}
Initial 3D tooth arrangement with FDI labels
and tooth-presence masks.
\par\vspace{4pt}

\textcolor{blue!75!black}{\bfseries Task\_Prompt:}\par
\textbf{Objective:}
Generate $M$ distinct treatment-intention combinations
ranked by plausibility (default $M=3$).
\par\vspace{3pt}

\textbf{Treatment Intentions:}
Arch expansion, midline improvement, overjet adjustment,
and overbite adjustment.
\par\vspace{3pt}

\textbf{General Principles:}\par
-- Measure arch widths and estimate incisor relationships
from the initial tooth geometry.\par
-- Jointly assess arch width, dental midline,
and incisor relationships.\par
-- Consider missing teeth and measurement uncertainty.\par
-- Propose geometrically plausible alternatives.
\par\vspace{3pt}

\textbf{Constraints:}\par
-- Use only initial-state patient information.\par
-- Encode intentions as $c\in\{0,1\}^{4}$
in the specified order.\par
-- Avoid duplicate or unsupported candidates.
\par\vspace{4pt}

\textcolor{blue!75!black}{\bfseries Output:}
$M$ ranked binary intention vectors with concise rationales.
\end{minipage}}
\endgroup
\caption{Summary of the policy agent prompt for
treatment-intention generation.}
\label{fig:supp_prompt}
\end{figure}








\section{Construction of the Tooth Action Prototype Bank}
\label{sec:supp_bank}

\noindent\textbf{Tooth relationships.}
The tooth-action prototype bank comprises local and pair branches.
The local branch retrieves historical tooth actions for the same 
FDI tooth label $k$ \cite{turp1995designating}.
The pair branch considers 30 adjacent tooth pairs along
the upper $(18\text{--}11,\,21\text{--}28)$ and lower
$(48\text{--}41,\,31\text{--}38)$ dental arches, as well as
eight bilateral tooth pairs:
$(13,23)$, $(14,24)$, $(15,25)$, $(16,26)$,
$(43,33)$, $(44,34)$, $(45,35)$, and $(46,36)$.
The bilateral pairs correspond to the canine, first-premolar,
second-premolar, and first-molar positions, following sites
used in transverse dental arch measurements
\cite{ozturk2023evaluation}.
These pairs capture transverse inter-tooth relationships
that complement those represented by adjacent pairs.
Both adjacent and bilateral pairs are also used to define
the neighborhood of each tooth for local geometric descriptors.
Missing teeth are masked in both branches.

\noindent\textbf{Geometric descriptors.}
Let $p_k$ denote the initial centroid of tooth $k$, 
$o_{j(k)}$ the mean centroid of teeth in the same jaw, 
$\sigma_k$ the three coordinate-wise standard deviations 
of its point cloud, and $\mathcal N(k)$ its neighbors 
defined by the adjacent and bilateral tooth pairs.
The geometric descriptors are
\begin{equation}
\begin{aligned}
 g_k^{\mathrm L}&=[p_k-o_{j(k)},\,\sigma_k,\,d_k,\,|\mathcal N(k)|],\\
 g_{k\ell}^{\mathrm P}&=[p_\ell-p_k,\,\|p_\ell-p_k\|_2],
\end{aligned}
\label{eq:supp_geometry}
\end{equation}
where $d_k=|\mathcal N(k)|^{-1}\sum_{\ell\in\mathcal N(k)}(p_\ell-p_k)$ 
for nonempty $\mathcal N(k)$ and $d_k=0$ otherwise.
The local and pair geometric descriptors have dimensions 
10 and 4, respectively.
Before standardization using training-set statistics,
the neighbor count is divided by a fixed constant of 5.

\noindent\textbf{Prototype keys and queries.}
As defined in Eq.~(4) of the main paper, the queries 
for the local and pair branches are constructed as
\begin{equation}
\begin{aligned}
q_k^{\mathrm L}&=\phi_k^{\mathrm L}(h_x,g_k^{\mathrm L},c),\\
q_{k\ell}^{\mathrm P}&=\phi_{k\ell}^{\mathrm P}(h_x,g_{k\ell}^{\mathrm P},c),
\end{aligned}
\label{eq:supp_queries}
\end{equation}
where $\phi$ concatenates the relevant initial-state features, 
geometric descriptors, and treatment intentions.
Historical keys are constructed in the same manner for 
each training case $n$.
The keys encode the initial-state information and treatment 
intentions, while the action values encode observed tooth 
actions from the initial to post-treatment arrangements.

\noindent\textbf{Action values.}
For historical case $n$, let $p_{n,k}$ and $p'_{n,k}$ 
denote the initial and post-treatment centroids of tooth $k$, 
respectively, and $R_{n,k}$ its observed rotation matrix.
The local and pair values encode individual and relative 
tooth actions:
\begin{equation}
\begin{aligned}
 V_{n,k}^{\mathrm L}&=[\Delta p_{n,k},\,\operatorname{vec}(R_{n,k}-I_3)],\\
 \Delta p_{n,k\ell}^{\mathrm{rel}}&=(p'_{n,\ell}-p'_{n,k})-(p_{n,\ell}-p_{n,k}),\\
 V_{n,k\ell}^{\mathrm P}&=[\Delta p_{n,k\ell}^{\mathrm{rel}},\,\operatorname{vec}(R_{n,k\ell}^{\mathrm{rel}}-I_3)],
\end{aligned}
\label{eq:supp_actions}
\end{equation}
where $\Delta p_{n,k}=p'_{n,k}-p_{n,k}$,
$R_{n,k\ell}^{\mathrm{rel}}=R_{n,\ell}R_{n,k}^{\top}$,
and $I_3$ denotes the $3\times3$ identity matrix.
Both action values are 12-dimensional.
For each tooth or tooth pair, action values are standardized
using the dimension-wise means and standard deviations
computed from valid training entries.
We implement prototype retrieval using a single-step
modern Hopfield update, which performs attention-based
associative retrieval of historical tooth-action features.

\section{Additional Results and Analysis}
\label{sec:supp_intervention}



\noindent\textbf{Effectiveness of JEPA pre-training.}
To further validate the effectiveness of JEPA pre-training for tooth alignment prediction, we conduct an ablation study based on the Geometry-only setting in Table 1 of the main paper. 
Specifically, we compare models trained with and without JEPA pre-training, while keeping the network architecture and downstream training settings unchanged.
As shown in Table~\ref{tab:supp_jepa}, compared with direct supervised training, JEPA pre-training improves performance across all four metrics, reducing ADD and PA-ADD by 4.53\% and 5.06\%, respectively. These results demonstrate that learning state transitions between initial and target tooth arrangements in the latent space through JEPA provides more effective state representations for tooth action prediction.

\begin{table}[h]
\centering
\caption{Effect of JEPA pre-training. Bold indicates the best results.}
\label{tab:supp_jepa}
\footnotesize
\setlength{\tabcolsep}{3pt}
\renewcommand{\arraystretch}{1.08}
\resizebox{0.95\columnwidth}{!}{%
\begin{tabular}{@{}lcccc@{}}
\toprule
Method & ADD$\downarrow$ & CSA$\uparrow$
& ME-ROT$\downarrow$ & PA-ADD$\downarrow$ \\
\midrule
w/o JEPA pre-training & 0.9463 & 0.9681 & 3.8949 & 0.8696 \\
w/ JEPA pre-training & \textbf{0.9034} &  \textbf{0.9712} &  \textbf{3.8606} &  \textbf{0.8256} \\
\bottomrule
\end{tabular}%
}
\end{table}

\noindent\textbf{Effectiveness of the Policy Agent.}
We compare the policy agent with exhaustive search over 
all 16 treatment intention combinations, keeping the 
dynamics model and evaluator unchanged.
As shown in Table~\ref{tab:supp_agent}, the Policy Agent 
reduces ADD and PA-ADD by $1.16\%$ and $1.61\%$, 
respectively, with comparable rotation accuracy, while 
reducing the number of candidate rollouts from 16 to 3.
These results suggest that the policy agent provides 
informative candidate proposals that facilitate 
outcome-based selection.

\begin{table}[h]
\centering
\caption{Effect of the Policy Agent. Bold indicates the best results.}
\label{tab:supp_agent}
\footnotesize
\setlength{\tabcolsep}{3pt}
\renewcommand{\arraystretch}{1.08}
\resizebox{0.90\columnwidth}{!}{%
\begin{tabular}{@{}lccccc@{}}
\toprule
Method & Candidates $M$ & ADD$\downarrow$ & CSA$\uparrow$ 
& ME-ROT$\downarrow$ & PA-ADD$\downarrow$ \\
\midrule
Exhaustive & 16 & 0.8940 & 0.9723 & \textbf{3.8160} & 0.8140 \\
Agent & 3 & \textbf{0.8836} & \textbf{0.9728} & 3.8181 
& \textbf{0.8009} \\
\bottomrule
\end{tabular}%
}
\end{table}

\noindent\textbf{Controlled interventions on treatment intentions.}
To illustrate how the dynamics model responds to different
treatment intentions, we conduct controlled interventions
on a test case with all four treatment intentions recorded
as positive.
We compare a condition with all four intentions disabled, 
four conditions with each intention individually enabled, 
and a condition combining all four intentions. 
All six predictions $\hat Y^c$ are independently rolled 
out from the same initial arrangement $X$ using the 
frozen dynamics model.

As shown in Table~\ref{tab:supp_P2202}, compared with the
setting with no intentions enabled, enabling arch expansion
reduces the width error by $69.3\%$, while midline improvement
reduces the midline error by $14.6\%$.
Similarly, overjet and overbite adjustments reduce their
corresponding errors by $16.5\%$ and $18.4\%$, respectively.
These results illustrate intention-specific responses in
the predicted tooth arrangements. Enabling all four
intentions yields the lowest errors across the six
settings, with a $21.3\%$ reduction in ADD.
Enabling a single treatment intention may also affect
other geometric relationships due to the coupling of
tooth movements.

\begin{table}[h]
\centering
\caption{Controlled interventions on treatment intentions.
A: arch expansion, M: midline improvement, 
OJ: overjet adjustment, OB: overbite adjustment.
Bold indicates the best results.}
\label{tab:supp_P2202}
\footnotesize
\setlength{\tabcolsep}{3pt}
\renewcommand{\arraystretch}{1.08}
\resizebox{0.90\columnwidth}{!}{%
\begin{tabular}{@{}ccccccccc@{}}
\toprule
A & M & OJ & OB &
Width$\downarrow$ & Mid$\downarrow$ &
OJ$\downarrow$ & OB$\downarrow$ & ADD$\downarrow$ \\
\midrule
\xmark & \xmark & \xmark & \xmark & 0.535 & 0.486 & 0.709 & 1.478 & 1.432 \\
\cmark & \xmark & \xmark & \xmark & 0.164 & 0.532 & 0.653 & 1.485 & 1.402 \\
\xmark & \cmark & \xmark & \xmark & 0.529 & 0.415 & 0.598 & 1.291 & 1.398 \\
\xmark & \xmark & \cmark & \xmark & 0.552 & 0.468 & 0.592 & 1.255 & 1.299 \\
\xmark & \xmark & \xmark & \cmark & 0.490 & 0.375 & 0.477 & 1.206 & 1.319 \\
\cmark & \cmark & \cmark & \cmark &
\textbf{0.162} & \textbf{0.341} &
\textbf{0.281} & \textbf{0.797} & \textbf{1.127} \\
\bottomrule
\end{tabular}%
}
\end{table}


\section{Training Objectives and Inference}
\label{sec:supp_training_inference}

Our framework is trained in three stages: JEPA pre-training,
prototype-grounded dynamics training, and evaluator training.
All tooth-wise losses are computed over valid teeth
$k\in\mathcal K$ and averaged over training cases.

\noindent\textbf{JEPA loss.}
To learn treatment-conditioned state transitions, we minimize
the discrepancy between the predicted and target tooth
representations:
\begin{equation}
 \mathcal L_{\mathrm{JEPA}}=
 \frac{1}{d|\mathcal K|}\sum_{k\in\mathcal K}
 \|\hat h_{y,k}-\operatorname{sg}(h_{y,k})\|_1.
\label{eq:supp_loss_jepa}
\end{equation}
Here $d=128$ denotes the feature dimension, and
$\operatorname{sg}$ denotes the stop-gradient operation.
Both representations are layer-normalized before computing
the loss. The target encoder $f_{\theta'}$ is updated by an
exponential moving average of the context encoder $f_\theta$.

\noindent\textbf{Dynamics loss.}
The prototype-grounded dynamics model is optimized using
a combination of geometric reconstruction, translation,
and rotation losses:
\begin{equation}
 \mathcal L_{\mathrm{dyn}}=
 \lambda_a\mathcal L_{\mathrm{ADD}}
 +\lambda_t\mathcal L_t+\lambda_r\mathcal L_R,
\label{eq:supp_loss_dynamics}
\end{equation}
where $\lambda_a$, $\lambda_t$, and $\lambda_r$ are
weighting coefficients that balance the contributions
of the three loss terms.

\noindent\textit{Geometric reconstruction loss.}
We adopt ADD to minimize the geometric discrepancy between
the predicted and ground-truth post-treatment tooth arrangements:
\begin{equation}
 \mathcal L_{\mathrm{ADD}}=\frac{1}{|\mathcal K|N}
 \sum_{k\in\mathcal K}\sum_{i=1}^{N}
 \|\hat Y_{ki}^{c}-Y_{ki}\|_2.
\label{eq:supp_loss_add}
\end{equation}
Here $\hat Y_{ki}^{c}$ and $Y_{ki}$ denote the corresponding
predicted and ground-truth points of tooth $k$, respectively,
and $N=512$ denotes the number of sampled points per tooth.

\noindent\textit{Translation loss.}
We supervise tooth-wise translation by minimizing the
squared Euclidean distance between the predicted and
ground-truth centroid displacements:
\begin{equation}
 \mathcal L_t=\frac{1}{|\mathcal K|}
 \sum_{k\in\mathcal K}
 \|\Delta\hat p_k-\Delta p_k\|_2^2,
\label{eq:supp_loss_translation}
\end{equation}
where $\Delta p_k$ denotes the ground-truth centroid
displacement from the initial tooth arrangement.

\noindent\textit{Rotation loss.}
We supervise tooth-wise rotation by minimizing the
squared Euclidean distance between the predicted and
ground-truth six-dimensional rotation representations:
\begin{equation}
 \mathcal L_R=\frac{1}{|\mathcal K|}
 \sum_{k\in\mathcal K}
 \|\hat r_k-r_k\|_2^2,
\label{eq:supp_loss_rotation}
\end{equation}
where $\hat r_k$ and
$r_k$ denote the predicted and ground-truth six-dimensional
rotation representations, respectively.

\noindent\textbf{Evaluator training.}
After training the dynamics model, we freeze its parameters
and independently roll out post-treatment tooth arrangements
under all 16 treatment intention combinations for each
training case.
For each patient, the clinician-designed target arrangement
$Y$ serves as the gold-standard reference, reflecting
patient-specific clinical decisions and coordinated tooth
actions.
Since one such target arrangement is available per patient,
we use $Y$ as the common reference for supervising the
evaluator across all candidate rollouts $\hat Y^c$.
Specifically, the evaluator is trained to predict the ADD
between each candidate and this reference, accounting for
both tooth positions and orientations.
Through this supervision, the evaluator learns from the
clinical experience embedded in historical treatment
outcomes, thereby providing a
preliminary assessment of candidate rollouts.

\noindent\textbf{Inference.}
During inference, the dynamics model and evaluator remain
frozen. Candidate rollouts are assessed using the predicted
ADD, and the candidate with the lowest predicted ADD is
selected. In the clinician-in-the-loop setting, revised
treatment intentions are used to generate updated
post-treatment tooth arrangements from the same initial
arrangement $X$.

\section{Evaluation Metrics}
\label{sec:supp_metrics}

Let $Y$ and $\hat Y^c$ denote the ground-truth and predicted
post-treatment tooth arrangements, respectively.
For each case, $\mathcal K$ denotes the set of valid tooth
labels, and $N$ denotes the number of sampled points per tooth.
We denote the corresponding points of tooth $k$ in $Y$
and $\hat Y^c$ by $Y_{ki}$ and $\hat Y_{ki}^{c}$, respectively.

\subsection{Geometric and Pose Metrics}

\noindent\textbf{Average Distance of Model (ADD).}
ADD measures the mean Euclidean distance between corresponding
points in the predicted and ground-truth tooth arrangements,
providing a direct measure of geometric alignment accuracy
\cite{wei2020tanet,wang2022tooth}.
\begin{equation}
 \mathrm{ADD}=\frac{1}{|\mathcal K|N}
 \sum_{k\in\mathcal K}\sum_{i=1}^{N}
 \|\hat Y_{ki}^{c}-Y_{ki}\|_2.
\label{eq:supp_add}
\end{equation}

\noindent\textbf{Procrustes Analysis ADD (PA-ADD).}
PA-ADD measures the ADD after rigidly aligning the predicted
tooth arrangement with the ground truth, thereby evaluating
alignment accuracy independently of the global pose
\cite{wei2020tanet}.
\begin{equation}
 \operatorname{PA\text{-}ADD}=\frac{1}{|\mathcal K|N}
 \sum_{k\in\mathcal K}\sum_{i=1}^{N}
 \|\hat Y_{ki}^{c}Q^*+u^*-Y_{ki}\|_2.
\label{eq:supp_paadd}
\end{equation}
Here $(Q^*,u^*)$ denotes the optimal rigid transformation
of the entire dentition.

\noindent\textbf{Cosine Similarity Accuracy (CSA).}
CSA measures the similarity between the predicted and
ground-truth tooth transformation matrices \cite{wang2022tooth}.
Let $\hat z_k=\operatorname{vec}(\hat T_k)$ and
$z_k^*=\operatorname{vec}(T_k^*)$, where $\hat T_k$ and
$T_k^*$ are the homogeneous transformation descriptors
constructed from the corresponding rotations and centroid
displacements.
\begin{equation}
 \mathrm{CSA}=\frac{1}{|\mathcal K|}
 \sum_{k\in\mathcal K}\frac12
 \left(1+\frac{\langle\hat z_k,z_k^*\rangle}
 {\|\hat z_k\|_2\|z_k^*\|_2}\right).
\label{eq:supp_csa}
\end{equation}

\noindent\textbf{Mean Error of Rotation (ME-ROT).}
ME-ROT evaluates the accuracy of tooth orientation prediction
by measuring the mean angular difference between the predicted
and ground-truth rotations \cite{wang2022tooth}.
Let $\theta_k=\arccos(\operatorname{clip}(
(\operatorname{tr}(\hat R_kR_k^{*\top})-1)/2,-1,1))$
denote the rotation error of tooth $k$.
\begin{equation}
 \operatorname{ME\text{-}ROT}
 =\frac{180}{\pi|\mathcal K|}
 \sum_{k\in\mathcal K}\theta_k.
\label{eq:supp_rot}
\end{equation}

\subsection{Treatment-Related Geometric Metrics}

Let $e_x$, $e_y$, and $e_z$ denote the transverse,
sagittal, and vertical axes of the anatomical reference
frame estimated from the initial tooth arrangement.

\noindent\textbf{Arch-width MAE (Width-MAE).}
Width-MAE measures the absolute discrepancy between the
predicted and ground-truth mean arch widths
\cite{lang2025validation}.
Let $\mathcal W$ denote the set of valid bilateral
tooth pairs, and $\hat p_k$ and $p_k$ denote the predicted
and ground-truth post-treatment tooth centroids, respectively.
For cases with at least three valid pairs, we compute
\begin{equation}
 E_{\mathrm W}=\left|\frac1{|\mathcal W|}
 \sum_{(k,\ell)\in\mathcal W}
 \bigl(\|\hat p_k-\hat p_\ell\|_2
 -\|p_k-p_\ell\|_2\bigr)\right|.
\label{eq:supp_width}
\end{equation}

\noindent\textbf{Midline MAE (Midline-MAE).}
Midline-MAE measures errors in the transverse offset
between the upper and lower dental midlines
\cite{lang2025validation}.
The predicted midline offset is defined as
$d(\hat Y^c)=\frac12\langle
\hat p_{11}+\hat p_{21}-\hat p_{41}-\hat p_{31},e_x\rangle$,
and $d(Y)$ is computed analogously using the ground-truth
tooth centroids. The midline error is
\begin{equation}
 E_{\mathrm M}=|d(\hat Y^c)-d(Y)|.
\label{eq:supp_midline}
\end{equation}

\noindent\textbf{Overjet MAE (OJ-MAE).}
OJ-MAE measures errors in the horizontal relationship
between the upper and lower incisors
\cite{hong2016improvement,lang2025validation}.
Let $\hat\ell_{u,r}$ and $\hat\ell_{l,r}$ denote the predicted
upper and lower central-incisor landmarks on side $r\in\{R,L\}$.
The predicted overjet is defined as
$\operatorname{OJ}_r(\hat Y^c)=
\langle\hat\ell_{u,r}-\hat\ell_{l,r},e_y\rangle$,
and $\operatorname{OJ}_r(Y)$ is computed analogously
using the ground-truth landmarks. The overjet error is
\begin{equation}
 E_{\mathrm{OJ}}=\frac12\sum_{r\in\{R,L\}}
 |\operatorname{OJ}_r(\hat Y^c)-\operatorname{OJ}_r(Y)|.
\label{eq:supp_oj}
\end{equation}

\noindent\textbf{Overbite MAE (OB-MAE).}
OB-MAE measures errors in the vertical relationship
between the upper and lower incisors
\cite{hong2016improvement,lang2025validation}.
The predicted overbite is defined as
$\operatorname{OB}_r(\hat Y^c)=
\langle\hat\ell_{l,r}-\hat\ell_{u,r},e_z\rangle$,
and $\operatorname{OB}_r(Y)$ is computed analogously
using the ground-truth landmarks. The overbite error is
\begin{equation}
 E_{\mathrm{OB}}=\frac12\sum_{r\in\{R,L\}}
 |\operatorname{OB}_r(\hat Y^c)-\operatorname{OB}_r(Y)|.
\label{eq:supp_ob}
\end{equation}
